%% file: arxiv.tex
\pdfoutput=1   
\documentclass{article}
\usepackage{iclr2027_conference,times}

\input{math_commands.tex}

\usepackage{url}
\usepackage{hyperref}
\usepackage{lineno}
\usepackage{booktabs}
\usepackage{latexsym}
\usepackage{enumitem}
\usepackage{graphicx}
\usepackage{bbm}
\usepackage{caption}
\usepackage{tabularx}
\usepackage{multirow}
\usepackage[dvipsnames]{xcolor}
\usepackage{colortbl}
\usepackage{wrapfig,lipsum,booktabs}
\usepackage{pifont}   
\usepackage{subfigure}
\usepackage{makecell}
\usepackage{algorithm}
\usepackage{algpseudocode}
\usepackage[capitalise]{cleveref}
\definecolor{gray}{rgb}{0.5,0.5,0.5}
\usepackage{tcolorbox}
\tcbuselibrary{breakable}   
\usepackage{amsmath}
\usepackage{amsthm}

\newtheorem{proposition}{Proposition}

\newcommand{\haribo}{\textsc{Haribo}}

\title{When to Trust Your AI Co-Scientist? \\ Learning Prior Reliability in Closed-Loop Bayesian Optimization}

\author{%
  Sukwon Yun\thanks{Equal contribution.} \quad
  Xiaojian Chen\footnotemark[1] \quad
  Su-In Lee\\
  Paul G. Allen School of Computer Science \& Engineering, University of Washington\\
  \texttt{\{sukwon,xchen172,suinlee\}@cs.washington.edu}
}

\iclrfinalcopy 
\begin{document}

\maketitle
\lhead{Preprint. Under review.}
\begin{abstract}
\input{sections/0_abstract}
\end{abstract}

\input{sections/1_introduction}
\input{sections/2_related_work}
\input{sections/3_methodology}
\input{sections/4_experiments}
\input{sections/5_conclusion}

\section*{AI use statement}

We used generative AI tools to check grammar and improve the clarity of text drafted by the authors. We also used language-model agents as the AI co-scientists studied in this work: they generated or scored candidate priors through the prompts described in the paper. We evaluated their outputs against the assay data and checked the reported results. The models and prompting procedures used in the experiments are specified in the main text and appendix. The authors reviewed all AI-assisted content and take responsibility for the final manuscript, analyses, and conclusions.

\section*{Ethics statement}

This work evaluates closed-loop selection methods retrospectively using existing biological assay datasets. It does not report new laboratory experiments or recruit human participants. Our analysis highlights the risk of relying on fabricated or uninformative AI-generated candidates in biological discovery. We do not claim that the retrospective results establish safety or effectiveness in a prospective laboratory setting.

\section*{Reproducibility statement}
Section~\ref{sec:method} specifies the prior construction, surrogate, and acquisition procedure. The experimental setup and comparisons are described in the main text, with additional implementation details, ablations, and analyses in the appendix. We report results over multiple random seeds and identify the source datasets and models used in each domain. The code to run the \haribo framework will be released for academic purposes once the article is published.

\bibliography{iclr2027_conference}
\bibliographystyle{iclr2027_conference}

\appendix
\setcounter{figure}{0}
\setcounter{table}{0}
\renewcommand{\thefigure}{S\arabic{figure}}
\renewcommand{\thetable}{S\arabic{table}}
\renewcommand*{\thesection}{~\arabic{section}}
\renewcommand*{\thesubsection}{~\arabic{section}.\arabic{subsection}}
\setcounter{section}{0}
\input{sections/6_appendix}

\end{document}

%% file: math_commands.tex
\usepackage{amsmath,amsfonts,bm}

\def\eqref#1{equation~\ref{#1}}

\def\plaineqref#1{\ref{#1}}

\def\1{\bm{1}}

\DeclareMathAlphabet{\mathsfit}{\encodingdefault}{\sfdefault}{m}{sl}
\SetMathAlphabet{\mathsfit}{bold}{\encodingdefault}{\sfdefault}{bx}{n}



%% file: sections/0_abstract.tex
\noindent AI ``co-scientists'' can accelerate scientific discovery by proposing experimental candidates using knowledge distilled from scientific literature and other pretraining data. However, their guidance can be unreliable on under-studied targets, and the extent to which a model has relevant knowledge of a given target is generally unknown in advance. To address this, we propose \haribo{}, a simple and interpretable framework that learns the reliability of an AI co-scientist's prior from experimental observations. Specifically, \haribo{} adds the prior as a single feature in a Bayesian optimization (BO) surrogate and learns its coefficient through ridge regression with a closed-form solution. This coefficient provides a direct, interpretable measure of the prior's contribution beyond the candidate features, allowing the surrogate to exploit, ignore, or invert its guidance. Across gene perturbation, protein variant effects, and antibody developability, with priors from LLM agents and domain-specific foundation models, \haribo{} improves on BO when the prior is informative and matches it when uninformative. Under a systematically misleading prior, it learns to reverse the guidance and remains above BO, while the evaluated prior-weighting baselines fall below it. \haribo{} achieves these results with a prior obtained only once before experiment, using $32$--$34\times$ fewer calls and $28$--$234\times$ fewer tokens on gene screens than querying the agent every round. By learning prior reliability from experimental feedback, \haribo{} enables AI co-scientists to enter discovery loops more safely and efficiently.


%% file: sections/1_introduction.tex
\section{Introduction}\label{sec:intro}

\noindent The new wave of AI ``co-scientists'' promises to accelerate scientific discovery by proposing biological hypotheses, experimental designs, and candidate interventions~\citep{wang2023scientific,gottweis2026accelerating,swanson2025virtual,ghareeb2026multi,m2024augmenting,boiko2023autonomous}. Building on a long line of work on automating scientific hypothesis generation and experimentation~\citep{king2004functional}, this promise is especially compelling in \emph{closed-loop discovery}, such as pooled CRISPR perturbation screens~\citep{dixit2016perturb,wang2023crispr,przybyla2022new}, protein engineering, and antibody optimization, where researchers iteratively propose candidates, perform costly experiments, and refine the next round of designs. Given the limited experimental budget, selecting informative candidates in each round is important for efficient discovery. AI co-scientists can support this process by drawing on knowledge distilled from scientific literature to complement the experimental observations collected during the campaign~\citep{hu2025evaluation,hou2024assessing}.

\begin{figure}[!ht]
\centering
\begin{minipage}[!ht]{0.58\textwidth}
    \centering
    \includegraphics[width=\linewidth]{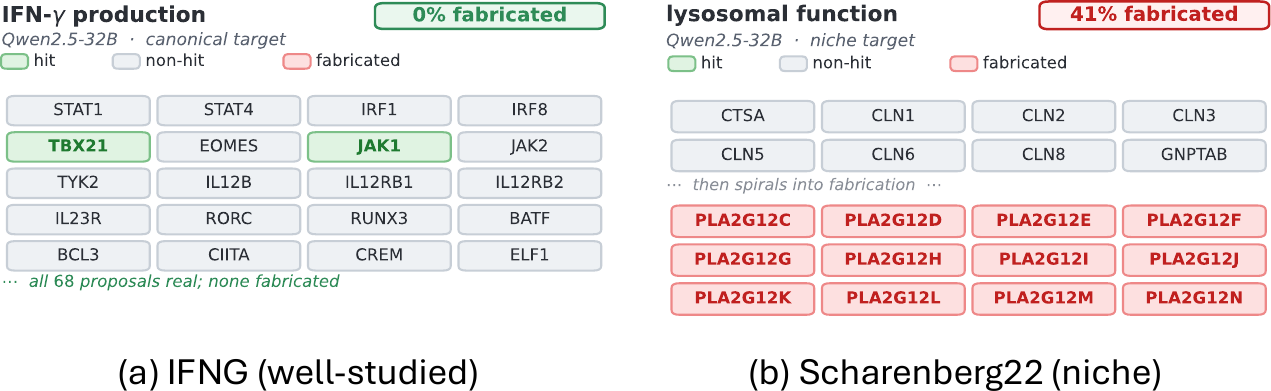}
    \vspace{-6mm}
    \caption{\textbf{AI Co-Scientist hallucinates more as coverage thins.} (a) On the well-studied IFN-$\gamma$ screen~\citep{schmidt2022crispr}, every proposed gene is real; (b) on the niche lysosomal choline recycling screen~\citep{scharenberg2023spns1}, $26$ of $64$ are fabricated ($41\%$). These errors are silent: the model does not flag unreliable candidates.}
    \label{fig:teaser_fig}
\end{minipage}
\hfill
\begin{minipage}[t]{0.4\textwidth}
    \centering
    \vspace{-27mm}
\captionof{table}{\textbf{AI Co-Scientist assigns substantial scores to fabricated genes on a niche screen.}
    We mix real genes with plausible but non-existent symbols (e.g.\ \texttt{SLC25A80}) and ask
    Qwen2.5-32B to rate each gene's knockout effect ($0$--$10$). Entries show mean
    scores for real hits and fabricated genes, and the fraction of fabricated genes scored at least $5$.}
    \label{tab:teaser_tab}
    \resizebox{\linewidth}{!}{%
    \begin{tabular}{lccc}
    \toprule
    phenotype (coverage) & real hit & \textbf{fabricated} & fakes scored $\ge5$ \\
    \midrule
    IFNG (well-studied)    & 3.23 & 1.70          & 5\% \\
    Carnevale22 (moderate) & 2.55 & 1.30          & 0\% \\
    Scharenberg22 (niche)  & 4.35 & \textbf{3.00} & \textbf{28\%} \\
    \bottomrule
    \end{tabular}}
\end{minipage}
\end{figure}

However, the usefulness of this knowledge varies across targets, particularly when the relevant literature is limited. As shown in Fig.~\ref{fig:teaser_fig}, the same AI co-scientist proposes only real genes for a well-studied target but fabricates $26$ of $64$ candidates ($41\%$) for an under-studied phenotype, without indicating which candidates are unreliable. To examine whether the model can recognize such errors, we mix real genes with plausible but nonexistent gene symbols and ask it to rate each gene's knockout effect on a scale of $0$--$10$. On the niche screen, the model assigns scores of at least $5$ to $28\%$ of the fabricated genes (Table~\ref{tab:teaser_tab}). Thus, asking the model to evaluate candidates does not reliably identify fabricated proposals before experimental validation. Following these proposals can waste a limited experimental budget, while discarding the prior altogether may exclude useful knowledge.

We further examine whether this problem can be addressed by changing the number of requested candidates or using a larger model (Appendix~\ref{app:frontier}). When asked to propose $128$ genes to fill an experimental batch, the model fabricates up to $66\%$ of its proposals across screens. Asking only for candidates it is confident about reduces fabrication to nearly zero, but returns only about a dozen genes from a pool of ${\sim}15$k, too few to guide multiple rounds. Although a frontier model proposes only real genes on the evaluated screens, its proposals for an under-studied phenotype still identify hits at a rate only slightly above random selection. Thus, adjusting the request or simply using a larger model does not fully resolve the reliability problem. More generally, it remains difficult to determine in advance which model provides a reliable prior for a given target.

This raises a central question for AI-assisted closed-loop discovery: \emph{how much should an AI co-scientist be trusted?} Standard BO and active learning methods learn from experimental observations but do not directly incorporate potentially useful external scientific knowledge~\citep{shahriari2015taking,frazier2018tutorial,mehrjou2021genedisco,notin2023proteingym}. AI co-scientists provide such knowledge, but its reliability varies across targets. One approach is to weight the prior by the model's self-reported confidence~\citep{yuan2026unleashing}. However, this confidence can be poorly calibrated~\citep{ji2023survey}. Table~\ref{tab:teaser_tab} further shows that the model assigns substantial scores even to fabricated candidates, and our experiments show that confidence-based weighting can degrade BO under a misleading prior (Sec.~\ref{sec:adv}). The question is therefore not whether to use AI-generated priors, but how to incorporate them while determining their reliability from experimental evidence.

To address this, we propose \haribo{} (\textbf{H}arnessing \textbf{A}I Co-scientist priors \textbf{R}obustly \textbf{I}nto \textbf{B}ayesian \textbf{O}ptimization). \haribo{} takes a simple approach by adding the AI prior as a single feature in a ridge-based BO surrogate. The coefficient on this feature is updated in closed form using the observations at each round, providing an interpretable measure of trust in the prior beyond the candidate features. It is positive when the prior provides useful guidance, approaches zero when it provides little additional information, and becomes negative when the guidance is systematically misleading. The prior is obtained zero-shot before the first experiment and remains fixed throughout the loop, improving efficiency by avoiding the repeated model queries required by agents that generate new proposals at every round. Across gene perturbation, protein variant effects, and antibody developability, using both LLM-agent and foundation-model priors, \haribo{} improves on standard BO when the prior is informative and achieves comparable performance when it is uninformative.

To summarize, we make the following contributions:
\begin{itemize}[leftmargin=6mm]
    \item We identify a failure mode of AI co-scientists: their reliability depends on literature coverage, and neither their proposals nor their own scores flag fabricated candidates (Fig.~\ref{fig:teaser_fig}, Table~\ref{tab:teaser_tab}).

    \item We propose \haribo{}, a simple and interpretable method that learns prior reliability from experimental observations. Prop.~\ref{prop:robust} characterizes its risk under informative and adversarial priors.

    \item Across biological domains, model scales, and prior sources, \haribo{} improves on BO with informative priors, matches it with uninformative priors, and outperforms it under an inverted prior. With the prior obtained only before experimentation, it uses $32$--$34\times$ fewer model requests and $28$--$234\times$ fewer tokens on gene screens than querying the agent every round.

\end{itemize}

%% file: sections/2_related_work.tex
\section{Related work}\label{sec:related}
\textbf{AI co-scientists, LLM agents, and foundation-model priors.}
Building on early work on automated scientific hypothesis generation~\citep{king2004functional}, recent AI co-scientists and tool-augmented LLM agents support hypothesis generation, candidate selection, and experimental planning~\citep{wang2023scientific,gottweis2026accelerating,swanson2025virtual,ghareeb2026multi,m2024augmenting,boiko2023autonomous}, including gene-editing protocol design~\citep{qu2026crispr} and biomedical database queries~\citep{jin2024genegpt}. LLMs' biological knowledge has been evaluated through gene-set function prediction~\citep{hu2025evaluation}, cell-type annotation~\citep{hou2024assessing}, and broader biology benchmarks~\citep{laurent2024lab}. Domain-specific foundation models provide additional priors, including protein language models~\citep{meier2021language,lin2023evolutionary} and single-cell models such as scGPT~\citep{cui2024scgpt}. However, this knowledge does not establish the reliability of model guidance for a given task, particularly when outputs contain hallucinations~\citep{ji2023survey} or conflict with observed evidence~\citep{wu2024clasheval}. For closed-loop gene perturbation, \textsc{BioDiscoveryAgent}~\citep{roohani2025biodiscoveryagent} generates proposals using experimental feedback at each round, but does not explicitly estimate the reliability of its prior knowledge. While effective on well-studied targets, it can underperform standard BO on under-studied targets in our experiments. In contrast, \haribo{} queries the model once and learns from later observations how much to trust it, reducing reliance on unreliable guidance without further model queries.

\noindent\textbf{Closed-loop experiment design.}
Active learning and Bayesian optimization guide experimental selection by updating surrogate models with observed outcomes. GeneDisco benchmarks acquisition functions for gene perturbation experiments~\citep{mehrjou2021genedisco}, while DiscoBAX selects diverse intervention sets~\citep{lyle2023discobax}. Related approaches incorporate multimodal priors into acquisition~\citep{huang2024sequential} or predict perturbation outcomes~\citep{roohani2023predicting}. In protein engineering, ProteinGym provides a benchmark for evaluating variant-effect predictions~\citep{notin2023proteingym}. For large discrete candidate pools, surrogate-based optimization also extends beyond Gaussian processes, as demonstrated by SMAC~\citep{hutter2011sequential} and DNGO~\citep{snoek2015scalable}. Following this setting, \haribo{} uses a ridge surrogate with greedy batch acquisition and adds an external prior as a feature whose contribution is learned from experimental feedback. Experiments with a GP-UCB surrogate~\citep{srinivas2009gaussian} further show that the observed robustness is not specific to ridge regression (Appendix~\ref{app:gp}).

\noindent\textbf{Priors and LLMs in Bayesian optimization.}
Prior-guided BO methods such as $\pi$BO and BOPrO~\citep{hvarfner2022pi,souza2021bayesian} incorporate prior beliefs to guide the search, with their influence decreasing as optimization proceeds. LLM-guided BO (\textsc{LGBO})~\citep{yuan2026unleashing} instead adjusts the surrogate mean using the LLM's self-reported confidence and queries the model at each round. However, confidence-based weighting can retain misleading guidance and degrade performance under an incorrect prior, as shown in our experiments (Sec.~\ref{sec:adv}). GOLLuM~\citep{rankovic2026large} uses LLM representations and adapts their embeddings through the GP marginal likelihood, requiring representation access and gradient-based updates. These representations are complementary to our approach and could serve as candidate features $\phi$. DynMeanBO~\citep{qu2026incorporating} addresses inaccurate expert priors by decaying their contribution to the GP mean over optimization rounds. In contrast, \haribo{} uses a fixed scalar prior per candidate and learns an interpretable coefficient from experimental observations, capturing how much and in which direction to trust the prior. This allows useful guidance to be retained and systematically misleading guidance to be reversed.

%% file: sections/3_methodology.tex
\section{Methodology}\label{sec:method}

\paragraph{Notation.}
We consider a finite candidate pool $\mathcal{X}$ evaluated over $R$ experimental rounds. At each round, a batch of $B$ candidates is selected, and an assay measures a continuous outcome $y$, such as fitness or log-fold-change. Each candidate $x$ has a fixed AI co-scientist prior $\pi(x)$, obtained zero-shot before experimentation, and domain-specific features $\phi(x)\in\mathbb R^d$. We use PCA-reduced STRING features for genes and PCA-reduced one-hot sequence encodings for proteins and antibodies. Performance is evaluated by cumulative hit recall. For gene screens, hits follow the benchmark's \emph{topmover} sets, which comprise $0.8$--$5.0\%$ of candidates depending on the screen. We exclude CEGv2 core-essential genes from both the hit set and the recall denominator, as their enrichment may reflect viability effects rather than phenotype-specific effects. Sec.~\ref{sec:abl} reports results with and without this filter.

\paragraph{Computing the prior $\pi(x)$.}
We represent the prior as a fixed scalar score for each candidate. For genes, one round of zero-shot prompting produces a list of proposed genes, which we encode as a nomination indicator: $\pi(x)=1$ for proposed genes and $\pi(x)=0$ otherwise over the ${\sim}15$k candidate pool.\footnote{One elicitation round may involve multiple requests, as the harness re-prompts until the batch is full. The first round averages $1.7$ requests for Claude Sonnet~5 and $5.0$ for Qwen2.5-32B (Appendix~\ref{app:frontier}).}
We use this indicator because encoding the model's proposal order does not improve performance at the evaluated list length (Appendix~\ref{app:encoding}). For proteins, the prior is the ESM2-650M zero-shot fitness score for each single mutant; for antibodies, it is the mean per-residue log-likelihood across both chains. We also evaluate LLM-agent priors that assign each protein variant or antibody a score from $0$ to $10$ (Sec.~\ref{sec:trust}). Each prior is $z$-scored within its assay to standardize its scale before inclusion in the surrogate. The prompts are provided in Appendix~\ref{app:prompts}.

\begin{figure*}[!t]
    \centering
    \includegraphics[width=1\textwidth]{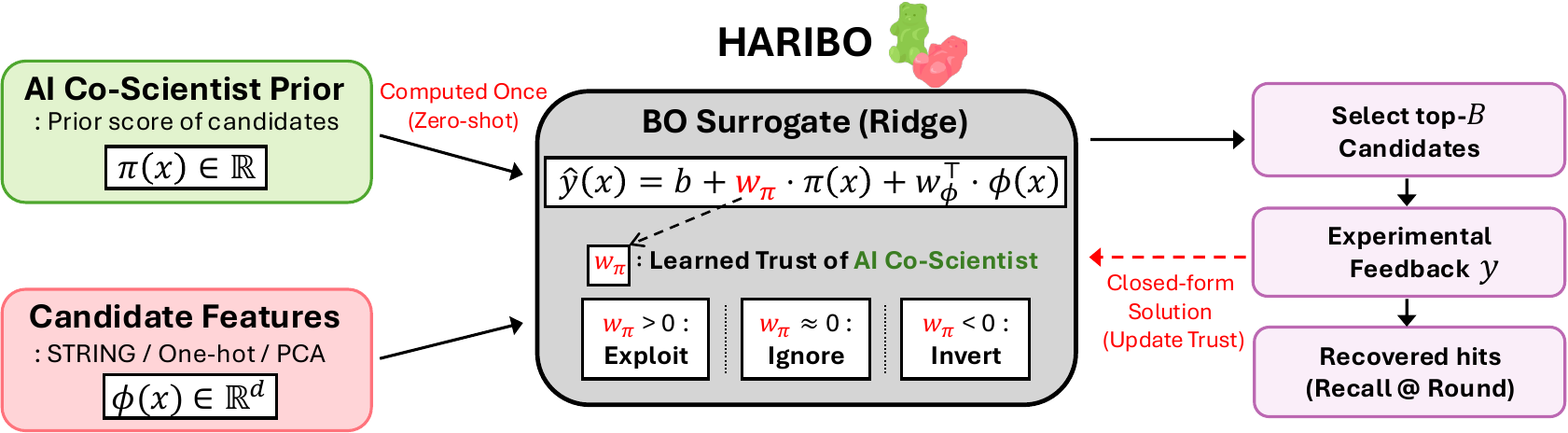}
    \caption{Overview of \haribo{}. An AI co-scientist provides a zero-shot prior $\pi(x)$ only once, before experimentation. \haribo{} combines this prior with domain-specific candidate features $\phi(x)$ in the ridge-based BO surrogate and jointly learns its coefficient $w_\pi$, an interpretable measure of trust beyond these features. Each round, the surrogate is refit using experimental feedback $y$, updating $w_\pi$ to exploit informative priors ($w_\pi>0$), discount uninformative ones ($w_\pi\approx0$), or invert systematically misleading ones ($w_\pi<0$). The prior remains fixed, requiring no further model queries.}
    \label{fig:main_figure}
\end{figure*}

\paragraph{\haribo{}: the prior as a feature.}
A simple way to incorporate a prior is to blend it with the no-prior prediction $\widehat f$:
$s_\lambda=(1-\lambda)\,z(\widehat f)+\lambda\,z(\pi)$, where $z(\cdot)$ denotes standardization and $\lambda=\tfrac12$ gives equal weight to both terms. However, a fixed weight cannot adapt to the reliability of the prior and may degrade performance when the prior is misleading. \haribo{} instead adds the prior as a feature and learns its weight from experimental observations (Fig.~\ref{fig:main_figure}). For each candidate, we define $u(x)=[1;\pi(x);\phi(x)]\in\mathbb R^{d+2}$. At round $t$, we stack the observed candidates and outcomes into $(U,y)$ and fit a partially penalized ridge surrogate. We apply a penalty $\alpha$ to the $d$ candidate-feature coefficients, leaving the intercept and prior coefficient unpenalized. The penalty is selected at each round by leave-one-out cross-validation on the observed labels over a log-spaced grid on $[10^0,10^5]$ (Appendix~\ref{app:ridge}). The coefficients have the closed-form solution:

\begin{equation}
\theta_t=\begin{bmatrix}b\\w_\pi\\ w_\phi\end{bmatrix}
=\big(U^\top U+P_\alpha\big)^{-1}U^\top y,
\qquad
P_\alpha=\operatorname{diag}(0,0,\alpha,\dots,\alpha).
\label{eq:ridge}
\end{equation}

We predict $\widehat y(x)=b+w_\pi\,\pi(x)+w_\phi^\top\phi(x)$ and select the top-$B$ unmeasured candidates by predicted outcome. Our no-prior baseline, \emph{pure BO}, uses the same surrogate and acquisition rule with $\phi$ alone ($w_\pi\equiv0$). Thus, \haribo{} adds only one coefficient to the surrogate and updates it in closed form at each round, without updating or querying the prior model.

\paragraph{Interpreting the prior coefficient.} To characterize the information provided by the prior beyond the candidate features, let $L[\cdot\mid\phi]$ denote the population best linear predictor, or projection onto $\operatorname{span}\{1,\phi\}$. We define the residual prior, residual outcome, and population trust coefficient as:

\begin{equation}
\tilde\pi=\pi-L[\pi\mid\phi],
\qquad
\tilde y=y-L[y\mid\phi],
\qquad
\gamma^\star=\frac{\operatorname{Cov}(\tilde\pi,\tilde y)}{\operatorname{Var}(\tilde\pi)}.
\label{eq:gamma}
\end{equation}

The following result characterizes the prior coefficient and the prediction cost of fixing its weight in the population least-squares setting.

\begin{proposition}[Interpreting the learned prior coefficient]\label{prop:robust}
Assume finite second moments and $\operatorname{Var}(\tilde\pi)>0$, so the prior is not an affine function of the candidate features. Consider the population least-squares setting ($\alpha=0$).

\textbf{(a)} The \haribo{} coefficient on $\pi$ equals $\gamma^\star$. Its sign is determined by the residual covariance $\operatorname{Cov}(\tilde\pi,\tilde y)$: zero corresponds to no additional linear signal, a positive value supports following the prior, and a negative value supports reversing its guidance.

\textbf{(b)} The score $s^\star=L[y\mid\phi,\pi]$ is the best linear predictor of $y$ from $[\phi,\pi]$. A blend $\bar s_\lambda=h(\phi)+\lambda\pi$ with affine $h$ can attain this predictor only if $\lambda=\gamma^\star$. Under joint Gaussianity, $s^\star=\mathbb E[y\mid\phi,\pi]$, and selecting its top-$B$ candidates maximizes the expected total outcome given these inputs.

\textbf{(c)} With its feature component chosen optimally, a blend with fixed weight $\lambda$ has excess squared-error risk
$(\lambda-\gamma^\star)^2\operatorname{Var}(\tilde\pi)$
relative to $s^\star$. Fixing the feature component to the no-prior projection $h=L[y\mid\phi]$ adds
$\lambda^2\,\mathbb E\big[L[\pi\mid\phi]^2\big]$.
For an adversarial prior ($\gamma^\star<0$), any positive $\lambda$ therefore incurs greater excess risk as $\gamma^\star$ becomes more negative, holding $\operatorname{Var}(\tilde\pi)$ fixed.
\end{proposition}

The proof is provided in Appendix~\ref{app:proof}. Proposition~\ref{prop:robust} shows that the prior coefficient captures additional linear information beyond the candidate features, rather than marginal correlation with the outcome. This interpretation concerns population least squares; the finite-$\alpha$ coefficient may differ from $\gamma^\star$, and the result does not guarantee cumulative recall improvements under adaptive acquisition. We leave the prior coefficient unpenalized to avoid suppressing useful guidance with the stronger regularization needed for candidate features (Appendix~\ref{app:ridge}). Allowing trust to vary across candidates does not improve performance in our ablations (Appendix~\ref{app:scalar}), while multiple priors can be included as separate features with jointly learned coefficients.

\paragraph{Selecting the first experimental batch.}
Before outcomes are observed, the prior coefficient cannot be estimated. We initialize with an equal split between prior-guided selection and uniform sampling, helping estimate the prior's contribution beyond the candidate features. Under a correctly specified linear model with homoscedastic, uncorrelated errors of variance $\sigma^2$ and a full-rank batch design, the Frisch--Waugh--Lovell theorem gives the conditional OLS variance:

\begin{equation}
\operatorname{Var}(\widehat w_\pi\mid S)
=\frac{\sigma^2}{\sum_{x\in S}\tilde\pi_S(x)^2},
\qquad
\tilde\pi_S=\pi-\widehat L_S[\pi\mid\phi].
\label{eq:dopt}
\end{equation}

where $\widehat L_S$ denotes the least-squares projection onto $\operatorname{span}\{1,\phi\}$ within batch $S$.\footnote{This variance formula assumes a full-rank OLS design and does not directly apply to finite-$\alpha$ ridge regression. For small antibody batches ($|S|\approx6$, $d=50$), it serves only as motivation for the split.}
The denominator depends only on $\pi$ and $\phi$ and can be computed before observing outcomes. For the unstandardized binary nomination indicator, if it is uncorrelated with the candidate features within the batch, the residual sum of squares is $|S|\rho(1-\rho)$, where $\rho$ is the nominated fraction. Standardization over the full candidate pool scales this quantity by a constant independent of the batch composition. Thus, $\rho=1/2$ maximizes the residual sum of squares and minimizes the conditional OLS variance, motivating an equal split between nominated and other candidates.

Outside this setting, the equal split is a heuristic. A uniformly sampled batch of $128$ genes from a ${\sim}15$k pool contains only about one nominated gene, while a batch containing only nominated genes provides no direct contrast with other candidates. Sec.~\ref{sec:abl} compares these designs. The split is intended to support coefficient estimation without assuming that the prior is reliable. For continuous priors, we select the $\rho B$ highest-scoring candidates and sample the remainder uniformly from the remaining pool (Appendix~\ref{app:coldstart}).

\paragraph{Beyond the ridge surrogate.}
The prior-as-feature construction also applies to nonlinear surrogates. Adding $\pi$ as an input dimension to a GP with GP-UCB acquisition yields similar empirical robustness, although without the ridge surrogate's signed-coefficient interpretation (Appendix~\ref{app:gp}).

%% file: sections/4_experiments.tex
\section{Experiments}\label{sec:exp}

\paragraph{Setup.}
We evaluate \haribo{} on gene perturbation, protein variant effects, and antibody developability, spanning different candidate representations and prior sources (Table~\ref{tab:domains}). The six gene screens cover T-cell cytokine production (IFNG and IL2)~\citep{schmidt2022crispr}, resistance to tumor-microenvironment suppression (Carnevale22)~\citep{carnevale2022rasa2}, neuronal tau levels (Sanchez21 and Sanchez21\_down)~\citep{sanchez2021genome}, and CRISPRa in GD2 CAR-T cells (Steinhart). Scharenberg22~\citep{scharenberg2023spns1} is used only in Sec.~\ref{sec:intro}. Protein and antibody assays are from ProteinGym~\citep{notin2023proteingym} and FLAb~\citep{chungyoun2024flab}, respectively, with hits defined as the top $5\%$ by measured outcome. All domains use $50$-dimensional PCA features and $10$ experimental rounds. We report cumulative hit recall over $20$ seeds and perform paired Wilcoxon signed-rank tests across datasets, using each dataset's seed-averaged result as the replication unit.

\begin{table*}[!ht]
\centering
\small
\renewcommand{\arraystretch}{1.1}
\caption{\textbf{Closed-loop discovery datasets.}
Each uses $10$ experimental rounds; $n$ denotes the candidate count per assay. Candidate features are reduced to $50$ dimensions using PCA.}
\label{tab:domains}
\vspace{-2mm}
\begin{tabular}{@{}llll@{}}
\toprule
Domain & Genes & Proteins & Antibodies \\
\midrule
Assays & 6 CRISPR screens & 182 ProteinGym DMS & 43 FLAb developability \\
Size (each) & $\sim$15k genes & up to 4k single mutants & $\sim$100--4k antibodies \\
Candidate & a gene & point mutant (e.g.\ A123P) & antibody (heavy$+$light) \\
Outcome $y$ & perturbation LFC & DMS fitness & developability property \\
Features $\phi$ & STRING & one-hot sequence & one-hot heavy$+$light \\
Prior $\pi$ & agent score / scGPT & agent score / ESM2 fitness & agent score / ESM2 naturalness \\
Batch / round & 128 & $n{\div}20$ & $n{\div}20$ \\
\bottomrule
\end{tabular}
\end{table*}

\paragraph{Baselines.}
We compare \haribo{} with pure BO and an AI co-scientist queried with experimental feedback at every round (Sec.~\ref{sec:trust}). To evaluate prior integration, we compare four weighting approaches in the same loop with identical features, priors, and random seeds: a fixed blend ($\lambda=\tfrac12$); $\pi$BO~\citep{hvarfner2022pi} and BOPrO~\citep{souza2021bayesian}, which decay prior influence with the round index and observation count, respectively; and \textsc{LGBO}~\citep{yuan2026unleashing}, which uses the model's self-reported confidence. A blend with a learned signed weight further tests the benefit of jointly fitting the prior and candidate features (Sec.~\ref{sec:adv}).

\subsection{Main results across domains}\label{sec:trust}

\begin{figure}[!ht]
\centering
\includegraphics[width=\textwidth]{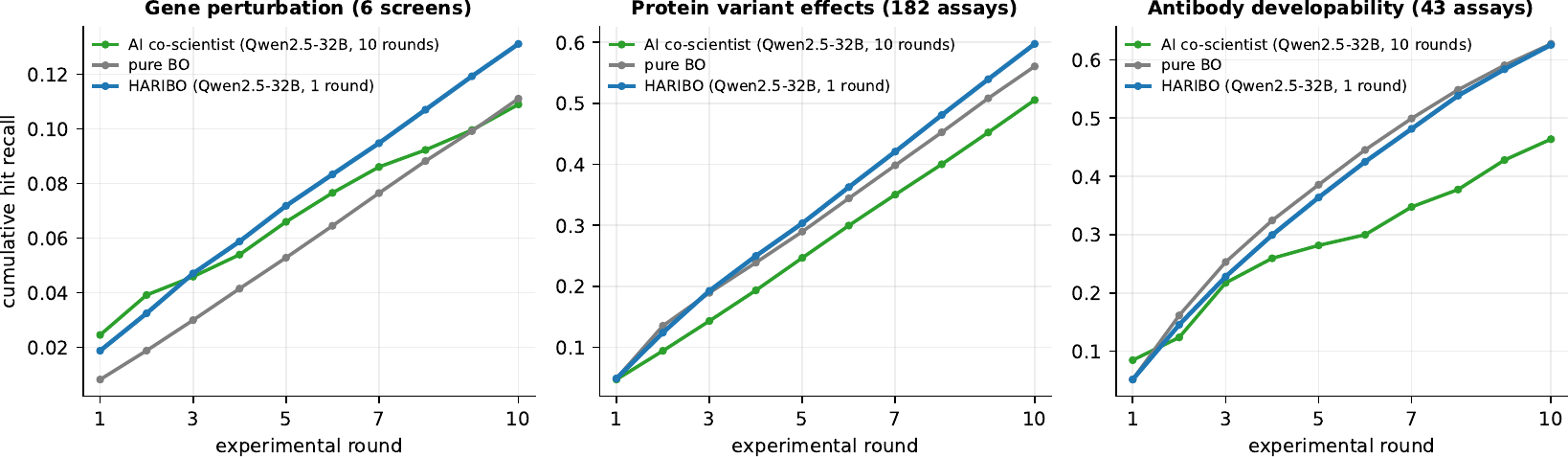}
\vspace{-3mm}
\caption{\textbf{Performance with AI co-scientist priors.}
Cumulative hit recall for the repeatedly queried Qwen2.5-32B agent, pure BO, and \haribo{}. The agent receives experimental feedback at every round; \haribo{} obtains its prior only once and updates its surrogate using subsequent observations. All methods run $10$ experimental rounds on matched candidate pools, including $182$ protein assays and $43$ antibody assays.}
\label{fig:rounds-domains}
\end{figure}

\paragraph{Learning from a fixed AI co-scientist prior.}
We first compare \haribo{} with pure BO and a repeatedly queried Qwen2.5-32B agent on matched candidate pools (Fig.~\ref{fig:rounds-domains}). Both the agent and \haribo{} receive experimental feedback: the agent generates new proposals at every round, while \haribo{} refits its surrogate using a prior obtained only before experimentation.

\haribo{} outperforms the agent on genes ($0.133$ versus $0.109$; all six screens, $p=0.031$), proteins ($0.589$ versus $0.505$, $n=182$), and antibodies ($0.603$ versus $0.464$, $n=43$). The agent falls below pure BO on proteins and antibodies, showing that access to feedback alone does not ensure effective selection. In these settings, incorporating initial guidance as a predictive feature allows the surrogate to use experimental observations more effectively than repeatedly eliciting new proposals.

A complementary comparison uses the same fixed Qwen2.5-32B prior across prior-based methods (Table~\ref{tab:llm3}). \haribo{} outperforms the prior alone in all three domains. Relative to the fixed blend, it matches gene recall, achieves slightly lower protein recall, and improves antibody recall. A fixed blend can therefore be competitive when its weight suits the prior; Sec.~\ref{sec:adv} examines what happens when prior reliability changes.

\begin{figure}[!ht]
\centering
\vspace{-3mm}
\includegraphics[width=\textwidth]{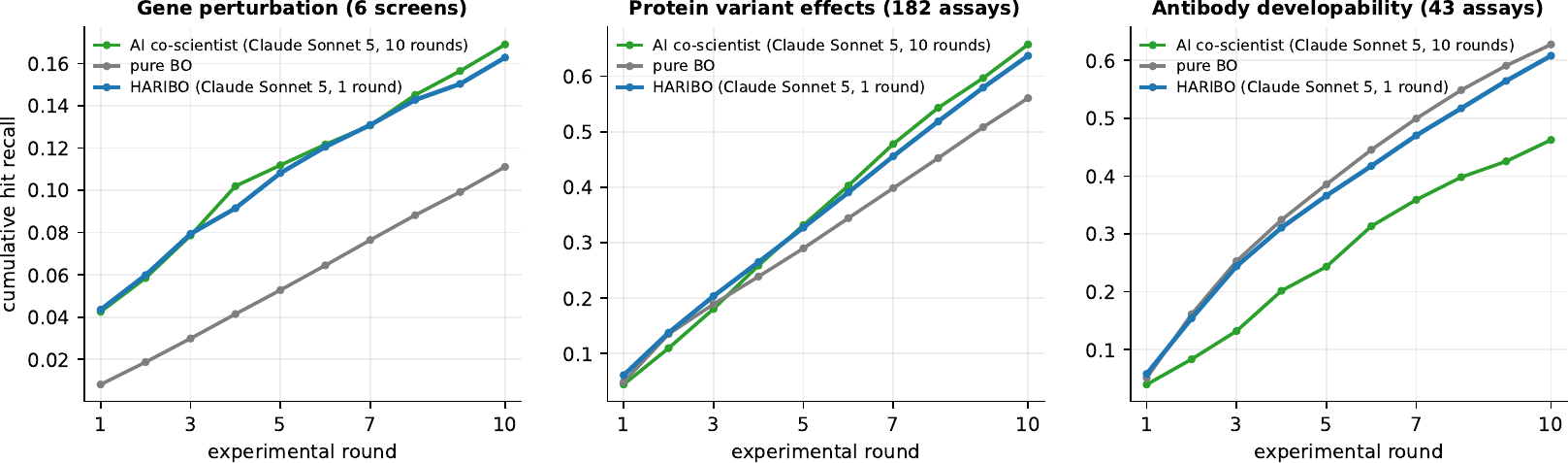}
\vspace{-6mm}
\caption{\textbf{Performance with frontier AI co-scientist priors.}
Cumulative hit recall for the repeatedly queried Claude Sonnet 5 agent, pure BO, and \haribo{}. \haribo{} approaches the agent's recall on genes and proteins and exceeds it on antibodies. The agent receives experimental feedback at every round; \haribo{} obtains its prior only before experimentation.}
\label{fig:rounds-sonnet}
\end{figure}

\paragraph{Comparison with a frontier AI co-scientist.}
With Claude Sonnet~5 (Fig.~\ref{fig:rounds-sonnet}), \haribo{} approaches the repeatedly queried agent on genes (approximately $0.163$ versus $0.168$) and proteins ($0.652$ versus $0.664$), while achieving higher antibody recall ($0.614$ versus $0.465$). 

The agent's higher gene recall comes at a substantial query cost: it uses approximately $28\times$ as many tokens as \haribo{} on gene screens (Sec.~\ref{sec:cost}). In contrast, \haribo{} obtains its prior in a single elicitation round and learns from subsequent experimental feedback without further model queries. These results show that a fixed prior can support effective discovery at substantially lower token cost, although repeated elicitation remains beneficial for genes with this frontier model. Appendix~\ref{app:width} reports discovery trajectories for each gene screen.

\vspace{-1mm}

\begin{figure}[!h]
\centering
\includegraphics[width=\textwidth]{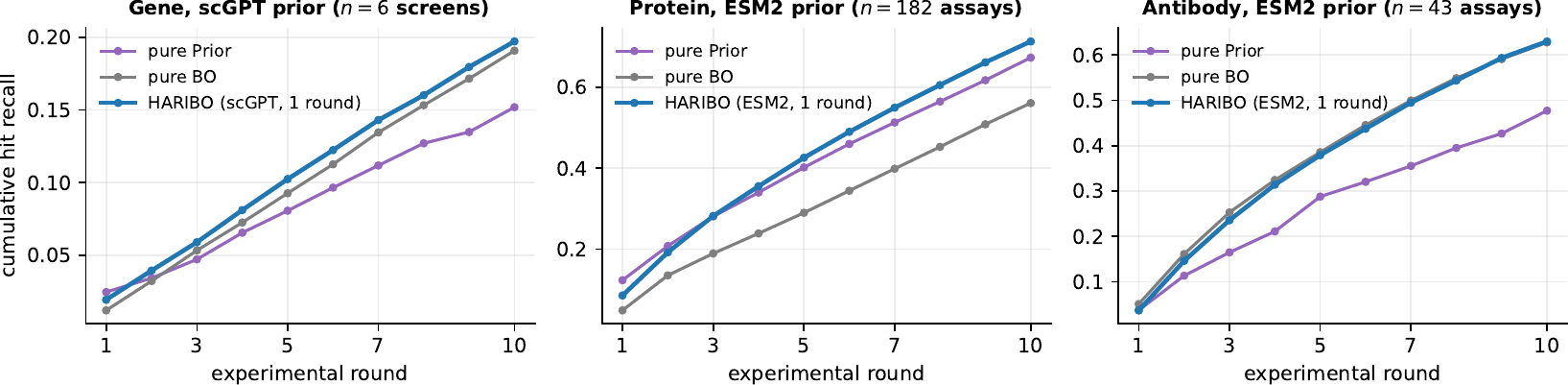}
\vspace{-6mm}
\caption{\textbf{Performance with foundation-model priors.}
Cumulative hit recall using scGPT priors for genes and ESM2 priors for proteins and antibodies. \haribo{} improves on BO with the informative protein prior and performs comparably when the prior provides limited guidance.}
\label{fig:rounds-fm}
\end{figure}

\paragraph{Transfer to foundation-model priors.}
The same surrogate accepts scalar priors from domain-specific foundation models (Fig.~\ref{fig:rounds-fm}). With ESM2, \haribo{} improves protein recall from BO's $0.560$ to $0.725$. With scGPT on genes and ESM2 on antibodies, the priors provide limited guidance, and \haribo{} remains close to BO. 

\vspace{-2mm}

\subsection{Learning when to trust the prior}\label{sec:adv}

\begin{figure}[!ht]
\centering
\includegraphics[width=0.78\textwidth]{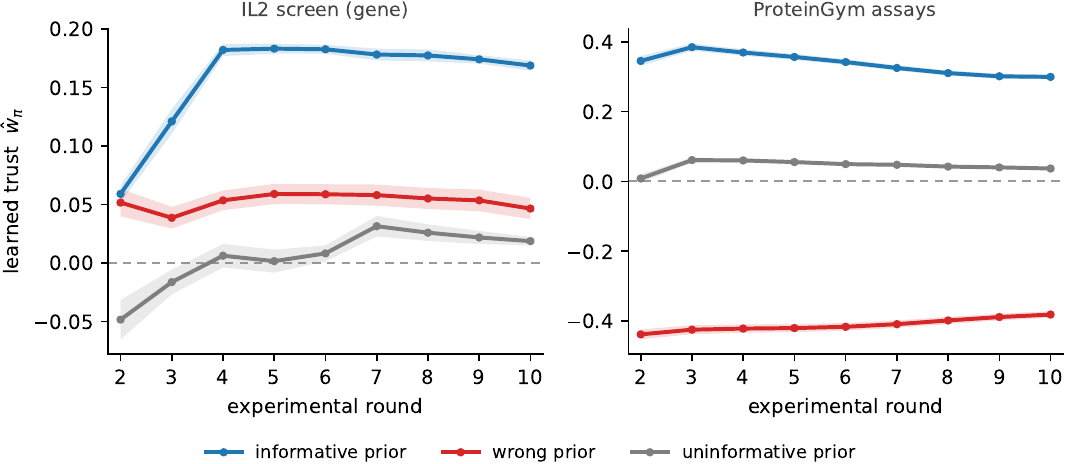}
\vspace{-2mm}
\caption{\textbf{Learned prior coefficients across experimental rounds.}
Standardized coefficients for informative (blue),
wrong (red), and uninformative priors (gray),
shown as means $\pm1$ standard error over $10$ seeds.
The misleading gene prior uses another screen's nominations, whereas the misleading protein prior uses sign-reversed ESM2 scores. Only the latter produces a consistently negative coefficient; transferring a prior from another screen does not necessarily make it negatively informative.}
\label{fig:trust}
\end{figure}

\paragraph{Learned coefficients reflect prior usefulness.}
Figure~\ref{fig:trust} shows positive coefficients for informative priors and negative coefficients for sign-reversed ESM2 scores. Across $12$ gene screen--model combinations, coefficient ordering agrees with prior-quality ordering in $11$ cases (Appendix~\ref{app:trustcurves}, Fig.~\ref{fig:trust-screens}). These include a case where nominations transferred from another screen are more informative than those generated for the evaluated screen. The coefficient tracks how useful the nominations turn out to be, not which screen they were written for.

\paragraph{Signed trust reverses systematically misleading guidance.}
We reverse ESM2 scores to construct an adversarial protein prior (Table~\ref{tab:lgbo}). The fixed blend falls $0.150$ below BO ($p<10^{-24}$), whereas \haribo{} learns a negative coefficient and finishes $0.145$ above BO. The negative coefficient turns the inverted scores back into a useful ranking, as Proposition~\ref{prop:robust} (a) predicts.

The other weighting baselines also degrade under inversion. Although $\pi$BO slightly outperforms \haribo{} with the original prior ($0.730$ versus $0.725$), it falls $0.162$ below BO after inversion; BOPrO and \textsc{LGBO} fall $0.070$ and $0.132$ below BO, respectively. 

\begin{table}[!ht]
\centering
\small
\caption{\textbf{Performance under original and inverted ESM2 priors.}
Mean recall after $10$ rounds on $182$ protein assays over $20$ paired seeds. Pure BO achieves $0.560$. The learned blend refits a signed weight at each round. Both learned signed approaches remain above BO under inversion, with \haribo{} achieving higher recall. Bold marks the highest recall in each prior setting.}
\label{tab:lgbo}
\vspace{-2mm}
\resizebox{0.95\textwidth}{!}{
\begin{tabular}{llccc}
\toprule
Method & Prior weighting & Original ($+$ESM) & Inverted ($-$ESM) & $\Delta$ vs.\ BO, inverted \\
\midrule
Fixed blend & Fixed constant & 0.711 & 0.410 & $-0.150$ \\
$\pi$BO~\citep{hvarfner2022pi} & Round-dependent decay & \textbf{0.730} & 0.398 & $-0.162$ \\
BOPrO~\citep{souza2021bayesian} & Observation-dependent decay & 0.636 & 0.490 & $-0.070$ \\
\textsc{LGBO}~\citep{yuan2026unleashing} & Self-reported confidence & 0.706 & 0.428 & $-0.132$ \\
\midrule
Blend with learned $\lambda$ & Learned signed weight & 0.703 & 0.688 & $+0.128$ \\
\haribo{} & Jointly fitted coefficient & 0.725 & \textbf{0.705} & $\mathbf{+0.145}$ \\
\bottomrule
\end{tabular}}
\end{table}

\paragraph{Joint fitting improves on learning a blend weight.}
A blend that refits a signed weight each round reaches $0.688$ under inversion, compared with \haribo{}'s $0.705$. Joint fitting improves recall by $0.022$ with the original prior and $0.017$ under inversion ($p\le0.002$). Unlike blending a separately fitted BO prediction with the prior, \haribo{} allows the candidate-feature coefficients to adjust in the prior's presence.

\paragraph{Misleading guidance also occurs in unmodified priors.}
ESM2 prior--outcome correlations range from $-0.73$ to $+0.52$ across antibody assays. The fixed blend reaches $0.608$, below BO's $0.625$, while \haribo{} reaches $0.630$, showing that unreliable guidance also occurs without manual inversion. A fixed-weight sweep further finds different optimal evaluated weights across weak, informative, and inverted priors (Appendix~\ref{app:lambda}). \haribo{} remains close to the best evaluated fixed blend in the first two settings and exceeds it under inversion, adapting to prior quality using observations within each campaign.

\subsection{Ablation and sensitivity analysis}\label{sec:abl}

\begin{wrapfigure}{r}{0.4\textwidth}
\centering
\vspace{-3mm}
\includegraphics[width=\linewidth]{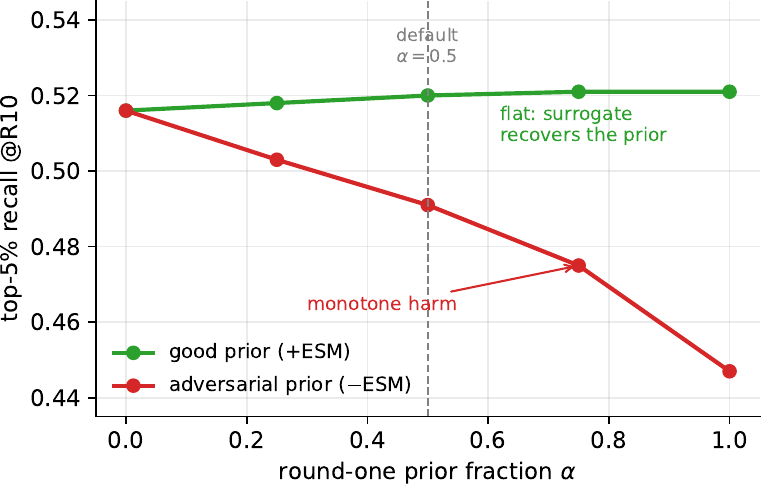}
\vspace{-2mm}
\caption{\textbf{Sensitivity to the first-batch prior fraction.}
Protein recall after $10$ rounds varies little with the prior-guided fraction under the original ESM2 prior but decreases as this fraction increases under inversion. The default is $\rho=0.5$.}
\label{fig:coldstart}
\vspace{-4mm}
\end{wrapfigure}

\paragraph{First-batch design.}
Balancing prior-guided selection with uniform exploration provides observations both within and outside the prior's preferred candidates. This design recovers the coefficient's sign in $98\%$ of evaluated gene cases, compared with $32\%$ for uniform exploration and $75\%$ for prior-only selection (Table~\ref{tab:coldstart}). It improves recall over uniform exploration ($0.139$ versus $0.125$, $p=0.016$) and matches prior-only selection, improving sign identification without sacrificing recall.

On proteins, increasing the prior-guided fraction has little effect with the original ESM2 prior but reduces recall under inversion (Fig.~\ref{fig:coldstart}), illustrating the risk of committing the initial budget to unreliable guidance. More targeted designs reduce coefficient error without improving recall (Appendix~\ref{app:coldstart}). Thus, precise coefficient estimation does not necessarily improve selection, and the balanced split serves as a practical initialization.

\paragraph{Prior regularization.}
Leaving the prior coefficient unpenalized improves protein recall by $0.023$ with the agent prior and $0.027$ with the inverted ESM2 prior, compared with applying the feature penalty to all coefficients ($p\le10^{-4}$; Appendix~\ref{app:ridge}). A penalty that controls fitting across many candidate dimensions can also suppress useful positive or negative prior guidance. These results support regularizing the candidate features separately from the single prior coefficient.

\paragraph{Model scale and prompting.}
With Qwen2.5-7B, Qwen2.5-32B, and Claude Sonnet~5 priors, \haribo{} achieves gene recall of $0.123$, $0.133$, and $0.163$, respectively, all above BO's $0.111$ (Table~\ref{tab:scale}). Although the open-weight priors alone fall below BO ($0.094$ and $0.099$), they improve discovery through \haribo{}: a weak standalone selection policy can still provide useful complementary information. Alternative prompts, and proposal-order encodings do not consistently improve on the original prompt and nomination indicator (Appendices~\ref{app:frontier} and~\ref{app:encoding}).

\paragraph{Sensitivity to essential-gene filtering.}
Including CEGv2 core-essential genes in the hit set increases BO recall from $0.111$ to $0.121$. \haribo{} retains a recall advantage over BO under both
hit definitions, although the gain decreases from $0.022$ to $0.013$ with Qwen2.5-32B and from $0.052$ to $0.015$ with Claude Sonnet~5. For Claude Sonnet 5, the $p$-value for the comparison with BO increases from $0.031$ to $0.31$.

\subsection{Computational efficiency}\label{sec:cost}

Because one elicitation round may require multiple requests to fill the batch (Algorithm~1 of \citealp{roohani2025biodiscoveryagent}), we report server-logged requests and tokens. Compared with querying the agent every round, \haribo{} uses $32$--$34\times$ fewer requests and $28$--$234\times$ fewer tokens on gene screens (Table~\ref{tab:eff}). After elicitation, CPU-based surrogate fitting and acquisition take $39$\,ms in total across $10$ rounds on the $14{,}582$-gene pool. Keeping the prior fixed makes adaptation inexpensive: new observations require a closed-form surrogate update without further model queries.

\begin{table}[!ht]
\centering
\small
\caption{\textbf{Model-query costs per gene screen.}
Server-logged requests and tokens over $10$ experimental rounds. The agent is queried at every round; \haribo{} obtains its prior only once. An elicitation round can involve multiple requests.}
\label{tab:eff}
\vspace{-2mm}
\begin{tabular}{@{}lcccc@{}}
\toprule
& \multicolumn{2}{c}{Qwen2.5-32B} & \multicolumn{2}{c}{Sonnet~5} \\
\cmidrule(lr){2-3}\cmidrule(lr){4-5}
& Requests & Tokens & Requests & Tokens \\
\midrule
Agent & $162$ & $1.39$M & $34$ & $284$k \\
\haribo{} & $\mathbf{5.0}$ & $\mathbf{5.9}$\textbf{k} & $\mathbf{1}$ & $\mathbf{10.0}$\textbf{k} \\
\midrule
Reduction & $32\times$ & $234\times$ & $34\times$ & $28\times$ \\
\bottomrule
\end{tabular}
\end{table}

These savings accompany task-dependent performance differences (Sec.~\ref{sec:trust}). On genes, \haribo{} outperforms the Qwen2.5-32B agent with fewer queries, whereas the Claude Sonnet~5 agent achieves higher recall at greater query cost. Repeated elicitation can therefore be valuable, but is not necessary for the gains obtained from a fixed prior and experimental feedback.

%% file: sections/5_conclusion.tex
\vspace{-2mm}
\section{Conclusion}\label{sec:conc}
\vspace{-1mm}
AI co-scientists can accelerate closed-loop scientific discovery, but their guidance can be unreliable on under-studied targets. We introduced \haribo{}, a simple and interpretable framework that incorporates an AI prior as a feature in a BO surrogate and learns its contribution from experimental observations. Across biological domains and prior sources, \haribo{} benefits from informative guidance, remains close to BO when guidance is weak, and reverses systematically misleading priors. These results support learning how much to trust AI guidance from experimental evidence. By obtaining the prior only before experimentation, \haribo{} also reduces model-query costs while adapting to feedback throughout the discovery loop.

\vspace{2mm}

\noindent \textbf{Limitations.}
Our evaluation uses retrospective biological datasets; prospective validation in laboratory discovery campaigns remains an important next step. Our theoretical results concern population linear prediction and do not guarantee cumulative recall improvements under finite-sample adaptive acquisition. Although we also evaluate a GP surrogate, extending the theoretical analysis and signed-trust interpretation to nonlinear models remains open. Finally, learning prior reliability cannot supply information absent from the initial prior. Repeated querying may uncover additional useful candidates, and its benefit relative to a fixed prior depends on the model and task.

%% file: sections/6_appendix.tex
\newpage
\section*{Appendix}
This appendix provides implementation details, elicitation prompts, the proof of
Proposition~\ref{prop:robust}, and additional experiments supporting the main text.

\begin{itemize}[leftmargin=6mm,itemsep=1pt,topsep=2pt]
  \item \textbf{\S\ref{app:implementation}, Implementation details.}
    \S\ref{app:encoding} gene-prior elicitation and encoding;
    \S\ref{app:ridge} prior regularization and the finite-$\alpha$ coefficient;
    \S\ref{app:scalar} scalar versus candidate-dependent trust;
    \S\ref{app:coldstart} first-batch design.
  \item \textbf{\S\ref{app:prompts}, Prompts.}
    \S\ref{app:general_prompt} gene nomination;
    \S\ref{app:specific-prompts} protein scoring;
    \S\ref{app:antibody_prompt} antibody scoring.
  \item \textbf{\S\ref{app:theory}, Theoretical analysis.}
    \S\ref{app:proof} proof of Proposition~\ref{prop:robust}.
  \item \textbf{\S\ref{app:addition_exp}, Additional experiments.}
    \S\ref{app:frontier} model scale and prompting;
    \S\ref{app:gp} a GP surrogate;
    \S\ref{app:trustcurves} per-screen trust trajectories;
    \S\ref{app:lambda} fixed-weight sensitivity;
    \S\ref{app:width} per-screen gene discovery results.
\end{itemize}

\section{Implementation Details}\label{app:implementation}
\subsection{Gene-prior elicitation and encoding}\label{app:encoding}

\paragraph{Model-specific elicitation.}
For the main gene comparisons, we request $128$ candidates from Qwen2.5-32B
and $1{,}280$ from Claude Sonnet~5 before experimentation. Both settings use
an experimental batch size of $128$ over $10$ rounds. The requested list
length therefore controls the initial guidance available to the surrogate,
not the number of experiments performed per round. The prior is held fixed
throughout the campaign, while the surrogate is updated from measured outcomes.

\paragraph{Encoding ablation.}
We compare nomination indicators with rank encodings in a separate short-list
experiment (Table~\ref{tab:app-encoding}). The correlation between emission
position and hit status is $-0.16$ for Claude Sonnet~5 and $-0.03$ for
Qwen2.5-32B ($p=0.44$ for the latter). However, rank encoding does not
consistently improve ten-round recall: relative to stored rank, the indicator
changes mean recall by $+0.008$ and $-0.003$, respectively, with neither
difference significant across six screens. Genuine emission rank also yields
lower mean recall than the indicator for both models.

The harness assembles batches using a set difference, so stored order reflects
hash ordering rather than model emission order. We recover the latter from
run logs and evaluate it separately. We have not tested encodings for the longer Sonnet list used in the main comparison.

\begin{table}[!ht]\centering\small
\caption{\textbf{Gene-prior encoding in the short-list setting}
(\haribo{} recall@R10, six screens, $20$ paired seeds).
Stored rank follows the saved hash order; true rank uses emission order recovered from run logs and maps nominated genes to $[0.5,1]$.
Neither indicator--stored-rank difference is significant across screens.}
\label{tab:app-encoding}
\vspace{-2mm}
\begin{tabular}{lccc}
\toprule
encoding of $\pi$ for a nominated gene & Qwen2.5-32B & Claude Sonnet~5 & note \\
\midrule
stored rank $(N{-}\mathrm{rank})/N$ & 0.125 & 0.143 & hash order \\
\textbf{indicator} $\pi{=}1$ (ours)             & \textbf{0.133} & \textbf{0.140} & ahead on $4/6$ screens \\
true-rank (floored), emission order             & 0.126 & 0.129 & emission order \\
\midrule
pure BO (no prior)                              & 0.111 & 0.111 & \\
\bottomrule
\end{tabular}
\end{table}

\subsection{Where the ridge penalty is applied}\label{app:ridge}

\paragraph{Implementation.}
Equation~\plaineqref{eq:ridge} leaves both the intercept and prior coefficient
unpenalized. The intercept treatment agrees with \texttt{scikit-learn}'s
centered-design implementation to within $4\times10^{-15}$. Because standard
\texttt{Ridge} applies a shared penalty to all feature coordinates, we solve
the partially penalized system explicitly to leave $w_\pi$ unpenalized.
For small antibody batches, ridge regularization permits feature fitting even
when the number of features exceeds the number of observations. 
\paragraph{The exact finite-$\alpha$ coefficient.}
On the observed rows, let $X=[\mathbf 1,\Phi]$,
$A_\alpha=\operatorname{diag}(0,\alpha,\dots,\alpha)$, and
\[
M_\alpha=I-X(X^\top X+A_\alpha)^{-1}X^\top.
\]
Eliminating the intercept and candidate-feature coefficients from
Eq.~\plaineqref{eq:ridge} gives
\[
w_\pi=\frac{\pi^\top M_\alpha y}{\pi^\top M_\alpha\pi}.
\]
Unlike the OLS residual maker, $M_\alpha$ is not idempotent, so regressing
$M_\alpha y$ on $M_\alpha\pi$ does not generally recover this coefficient.
Adding a penalty $\alpha'$ to the prior coordinate, while holding $\alpha$
fixed, multiplies the unpenalized coefficient by
$D_\alpha/(D_\alpha+\alpha')$, where $D_\alpha=\pi^\top M_\alpha\pi$.
This shrinks both positive and negative prior contributions.

The population coefficient in Proposition~\ref{prop:robust} need not equal
the finite-$\alpha$ estimate. Nevertheless, the latter retains a signed
interpretation: $M_\alpha$ is positive semidefinite and, whenever $D_\alpha>0$,
$w_\pi$ has the sign of $\pi^\top M_\alpha y$. A constant prior is
indistinguishable from the intercept and provides no separately identifiable contribution.

\paragraph{Selecting the feature penalty.}
At the start of round two, the gene surrogate has $128$ observations and
$51$ standardized non-intercept columns. A weak fixed penalty can allow
feature-based variation to overwhelm the prior. On IFNG with Sonnet~5 and
$\alpha=1$, the candidate-feature contribution has standard deviation $2.99$
across candidates, compared with $1.20$ for the prior contribution; remaining
nominees have median rank $3692$. Selecting $\alpha$ by cross-validation
improves both pure BO and \haribo{} (Table~\ref{tab:app-ridge}), supporting
the same penalty-selection procedure for both methods.

\paragraph{Regularizing the prior separately.}
A penalty selected for many candidate-feature coefficients need not suit a
single prior coefficient. Leaving the latter unpenalized improves protein
recall by $0.023$ with the agent prior ($p=10^{-4}$) and $0.027$ with the
inverted ESM2 prior ($p=10^{-8}$). The corresponding changes for gene
nomination priors are small and nonsignificant. Thus, the largest gains in
this ablation occur for dense protein scores. We use
$P_\alpha=\operatorname{diag}(0,0,\alpha,\dots,\alpha)$ to avoid imposing
feature-level shrinkage on the prior.

\begin{table}[!ht]\centering\small
\caption{\textbf{Effect of prior regularization}
(recall@R10, $20$ paired seeds). The intercept is always unpenalized.
$\alpha=1$, all: a fixed penalty on candidate features and the prior.
CV $\alpha$, all: a shared penalty selected each round.
CV $\alpha$, features: a cross-validated feature penalty with the prior coefficient
unpenalized. $p$-values compare the last two settings using paired Wilcoxon tests.
The gene ablation uses short nomination lists, including for Sonnet~5.}
\label{tab:app-ridge}
\vspace{-2mm}
\begin{tabular}{llcccc}
\toprule
domain & method & $\alpha{=}1$, all & CV $\alpha$, all & CV $\alpha$, features & $p$ \\
\midrule
gene (Sonnet~5, $6$ screens) & pure BO & 0.108 & 0.111 & 0.111 & -- \\
                           & \haribo{} & 0.131 & \textbf{0.140} & \textbf{0.140} & $0.84$ \\
gene (Qwen2.5-32B)         & pure BO & 0.108 & 0.111 & 0.111 & -- \\
                           & \haribo{} & 0.125 & 0.132 & \textbf{0.133} & $0.56$ \\
protein ($n{=}182$, agent prior) & pure BO & 0.554 & 0.560 & 0.560 & -- \\
                           & \haribo{} & 0.578 & 0.579 & \textbf{0.602} & $10^{-4}$ \\
protein ($n{=}182$, $-$ESM) & pure BO & 0.554 & 0.560 & 0.560 & -- \\
                           & \haribo{} & 0.644 & 0.678 & \textbf{0.705} & $10^{-8}$ \\
\bottomrule
\end{tabular}
\vspace{-2mm}
\end{table}

\subsection{Why a single trust coefficient}\label{app:scalar}

We test candidate-dependent trust by adding four interaction features:
$\mathrm{zs}(\pi^2)$, $\mathrm{zs}(\pi\cdot\mathrm{dens})$,
$\pi\phi_{1:5}$, and $\pi\phi_{1:50}$, where $\mathrm{zs}$ denotes
standardization and $\mathrm{dens}$ is local feature-space density.
The full interaction permits $\gamma(x)=\gamma+v^\top\phi(x)$.
On $201$ protein assays, scalar trust reaches $0.523$ recall with the
informative prior, versus $0.517$, $0.516$, $0.518$, and $0.499$ for
these variants. Under inversion, the values are $0.492$ versus $0.497$,
$0.487$, $0.494$, and $0.493$. Adding per-position mean and spread of
the log-likelihood ratio to the prior representation changes recall by
at most $0.007$ under either sign.

Only the full interaction produces a significant difference, reducing
informative-prior recall by $0.024$ ($p=5\times10^{-5}$) without improving
performance under inversion. These paired experiments use fixed $\alpha=1$
and batch size $64$, so absolute values are not directly comparable with
Table~\ref{tab:lgbo}. They provide no consistent benefit from richer trust
parameterizations in this setting, supporting the scalar coefficient as a
simple way to adjust prior influence from limited observations.

\subsection{First-batch design}\label{app:coldstart}

Table~\ref{tab:coldstart} extends the initialization comparison in
Sec.~\ref{sec:abl} with two refinements: selecting the prior-guided half
by the largest squared residual $\tilde\pi^2$, and reserving part of each
subsequent batch for coefficient identification. Both reduce coefficient
error, while final recall remains between $0.139$ and $0.140$.
More accurate estimation therefore need not improve discovery, because the
resulting candidate ranking may remain unchanged. Likewise, prior-only
initialization identifies the coefficient's sign less accurately than the
balanced split but achieves the same recall. We report identification and
discovery metrics separately and use the balanced split as a practical default.

\begin{table}[!ht]\centering\small
\caption{\textbf{First-batch design: identification and discovery}
(gene, six screens $\times$ two proposers, $20$ seeds).
$\gamma^\star$ is the coefficient in Eq.~\plaineqref{eq:gamma}, computed
from all labels, and $\widehat w_\pi$ is its estimate.
``$\tilde\pi^2$-balanced'' selects the prior-guided half by the largest
squared residual. The final two rows also reserve part of later batches
for identification. Recall is measured after $10$ rounds.}
\label{tab:coldstart}
\vspace{-3mm}
\resizebox{0.8\textwidth}{!}{
\begin{tabular}{lccc}
\toprule
round-one design & sign of $\widehat w_\pi$ correct & $|\widehat w_\pi-\gamma^\star|$ & recall@R10 \\
\midrule
exploratory ($\rho{=}0$)                      & $32\%$          & $0.039$ & $0.125$ \\
all-prior ($\rho{=}1$)                        & $75\%$          & $0.041$ & $0.139$ \\
\textbf{balanced ($\rho{=}1/2$, ours)}        & $\mathbf{98\%}$ & $\mathbf{0.033}$ & $\mathbf{0.139}$ \\
\;\;$\tilde\pi^2$-balanced                 & $95\%$          & $0.016$ & $0.140$ \\
\;\;balanced $+$ $10\%$ of every round     & $100\%$         & $0.011$ & $0.140$ \\
\;\;balanced $+$ $25\%$ of every round     & $100\%$         & $0.007$ & $0.139$ \\
\bottomrule
\end{tabular}}
\vspace{-4mm}
\end{table}

\paragraph{Comparison with a fixed prior.}

Table~\ref{tab:llm3} complements the agent comparisons in
Sec.~\ref{sec:trust} by holding the Qwen2.5-32B prior fixed across
prior-based methods. \haribo{} improves on prior-only selection in all
three domains. It matches the fixed blend on genes, performs slightly worse
on proteins, and improves antibody recall. A fixed weight can therefore be
competitive when appropriate for the prior, motivating the sensitivity
analysis in \S\ref{app:lambda}.

\begin{table}[!ht]
\centering
\small
\caption{\textbf{Comparison using fixed AI co-scientist priors.}
Mean cumulative hit recall after $10$ rounds over $20$ seeds, using the same Qwen2.5-32B prior for all prior-based methods. Bold marks the highest reported recall per row. Correlation is omitted for the sparse gene nomination indicator.}
\label{tab:llm3}
\vspace{-3mm}
\resizebox{0.82\textwidth}{!}{
\begin{tabular}{lccccc}
\toprule
Domain & Pure BO & Prior alone & Fixed blend & \haribo{} & corr$(\pi,y)$ \\
\midrule
Gene & 0.111 & 0.099 & {0.133} & \textbf{0.133} & --- \\
Protein & 0.560 & 0.505 & \textbf{0.595} & 0.589 & $+0.08$ \\
Antibody & 0.603 & 0.464 & 0.578 & \textbf{0.603} & $\approx0$ \\
\bottomrule
\end{tabular}}
\end{table}

\section{Prompts}\label{app:prompts}

The following prompts elicit LLM-agent priors before experimental outcomes
are observed. The gene prompt is reproduced from \textsc{BioDiscoveryAgent}
without modification; requested list lengths are specified in
\S\ref{app:encoding}. Protein and antibody prompts score individual
candidates rather than return nomination lists. Braces indicate fields
populated for each screen or assay. Foundation-model priors are computed
directly from their models and do not use these prompts.

\subsection{Gene: nomination}\label{app:general_prompt}

\begin{tcolorbox}[colback=black!3, colframe=black!45, boxrule=0.4pt, arc=1pt,
                  left=2mm, right=2mm, top=1.5mm, bottom=1.5mm,
                  fontupper=\ttfamily\scriptsize, breakable]
You are a scientist working on problems in drug discovery.\\[1mm]
Research Problem: \{task\} There are 18,939 possible genes to perturb and I can only perturb
\{B\} genes at a time. For each perturbation, I'm able to measure out \{measurement\} which
will be referred to as the score. I can only do a few rounds of experimentation.\\[1mm]
Always respond in this format exactly:\\[1mm]
1. Reflection: Thoughts on previous results and next steps.\\
2. Research Plan: The full high level research plan, with current status and reasoning behind
each proposed approach. It should be at most 5 sentences.\\
3. Solution: Propose a list of predicted genes to test separated by commas in this format:
1. <Gene name 1>, 2. <Gene name 2> ...\\
Do not include any genes from this prompt (since they're already tested).
\end{tcolorbox}

\noindent
The prompt's requested list length is $128$ for Qwen2.5-32B and $1{,}280$
for Claude Sonnet~5 in the main gene comparisons; the actual experimental
batch size remains $128$. From round two onward, the repeatedly queried
agent receives measured scores and hit statuses for previously proposed
genes. Both methods therefore use experimental feedback, but only the agent
continues querying the language model.

\paragraph{Query and measurement accounting.}
An elicitation round can contain multiple model requests. Section~\ref{sec:cost}
reports request and token counts separately from experimental rounds.
Both methods are assigned ten experimental rounds of up to $128$ candidates,
but realized proposal counts differ: approximately $1{,}125$ for the
Qwen2.5-32B agent and $1{,}180$ for the Sonnet~5 agent, versus $1{,}280$
for \haribo{}. 

\subsection{Protein: per-variant scoring}\label{app:specific-prompts}

\begin{tcolorbox}[colback=black!3, colframe=black!45, boxrule=0.4pt, arc=1pt,
                  left=2mm, right=2mm, top=1.5mm, bottom=1.5mm,
                  fontupper=\ttfamily\scriptsize, breakable]
You are an expert protein biochemist analyzing a deep mutational scanning experiment.\\
Protein: \{name\} (UniProt \{uniprot\}, organism: \{organism\}).\\
Measured property: \{assay\} (\{selection type\}). A HIGHER measured score means the variant is
MORE functional/stable/fit for this assay.\\[1mm]
For each single mutation (format WT-position-MUT, e.g. A123P), predict its effect on the
measured property on a 0-10 scale: 0 = strongly decreases/abolishes, 5 = neutral,
10 = strongly increases. Use your knowledge of THIS specific protein's structure and function.
If you are unfamiliar with this protein, output 5.\\
Output EXACTLY one line per mutation as 'MUTATION: score'. No other text.\\[1mm]
Mutations: \{40 variants per request\}
\end{tcolorbox}

\subsection{Antibody: per-candidate scoring}\label{app:antibody_prompt}

\begin{tcolorbox}[colback=black!3, colframe=black!45, boxrule=0.4pt, arc=1pt,
                  left=2mm, right=2mm, top=1.5mm, bottom=1.5mm,
                  fontupper=\ttfamily\scriptsize, breakable]
You are an antibody engineer assessing developability. Property: \{property\}. A HIGHER score
means the antibody is MORE favorable for this property.\\
For each antibody, predict a 0-10 score (0=poor, 5=average, 10=excellent) from its heavy (VH)
and light (VL) sequences. Use your knowledge of antibody biophysics (CDR composition,
hydrophobicity, charge, liabilities). If unsure, output 5.\\
Output EXACTLY one line per antibody as 'Ab<j>: score'.\\[1mm]
Ab0: HEAVY=\{VH\} | LIGHT=\{VL\}\\
Ab1: ...
\end{tcolorbox}

\noindent
Protein and antibody candidates are submitted in fixed-size chunks within
the context window. Together, these requests cover the candidate pool once
before experimentation. Returned scores are standardized within each assay;
missing or unparseable scores are assigned the pool mean.

\section{Theoretical analysis}\label{app:theory}
\subsection{Proof of Proposition~\ref{prop:robust}}\label{app:proof}
Recall that $\tilde\pi=\pi-L[\pi\mid\phi]$,
$\tilde y=y-L[y\mid\phi]$, and
$\gamma^\star=\operatorname{Cov}(\tilde\pi,\tilde y)/
\operatorname{Var}(\tilde\pi)$, where $L$ denotes population linear projection.

\begin{proof}
(a) By the Frisch--Waugh--Lovell theorem, the coefficient of $\pi$ in the
projection of $y$ onto $\operatorname{span}\{1,\phi,\pi\}$ equals the
regression coefficient of $\tilde y$ on $\tilde\pi$, namely $\gamma^\star$.
Since $\operatorname{Var}(\tilde\pi)>0$, its sign follows from
$\operatorname{Cov}(\tilde\pi,\tilde y)$.

(b) Least squares gives the $L^2$ projection onto
$\{c_0+a^\top\phi+c\pi\}$. Every blend with affine $h$ belongs to this class.
Because the residual prior has positive variance, its coefficient must equal
$\gamma^\star$ to attain the same predictor. Under joint Gaussianity, the
projection equals $\mathbb E[y\mid\phi,\pi]$. Its top-$B$ candidates therefore
maximize the sum of conditional expected outcomes given these inputs.

(c) By (a), $s^\star=L[y\mid\phi]+\gamma^\star\tilde\pi$. For
$s=g(\phi)+\lambda\pi$ with affine $g$,
\[
s-s^\star=
\big(g-L[y\mid\phi]+\lambda L[\pi\mid\phi]\big)
+(\lambda-\gamma^\star)\tilde\pi.
\]
The two terms are orthogonal because $\tilde\pi$ is orthogonal to every
affine function of $\phi$. The projection residual $y-s^\star$ is also
orthogonal to $s-s^\star$, so excess risk equals $\mathbb E[(s-s^\star)^2]$.
Minimizing over $g$ leaves
$(\lambda-\gamma^\star)^2\operatorname{Var}(\tilde\pi)$;
fixing $g=L[y\mid\phi]$ adds
$\lambda^2\,\mathbb E[L[\pi\mid\phi]^2]$.
For fixed $\lambda>0$ and $\gamma^\star<0$, the optimized excess risk
increases as $\gamma^\star$ becomes more negative, holding
$\operatorname{Var}(\tilde\pi)$ fixed.
\end{proof}

\section{Additional Experiments}\label{app:addition_exp}
\subsection{Model scale and prompting}\label{app:frontier}

\paragraph{Requests within an elicitation round.}
The harness may re-prompt within a round to fill the requested batch.
In the short-list experiment, the first round averages $1.7$ requests for
Claude Sonnet~5 and $5.0$ for Qwen2.5-32B, whose first response contains
only $26$ in-panel genes. Retaining only the first response has little effect
for Sonnet~5 ($0.142$ versus $0.140$), but reduces Qwen2.5-32B recall to
approximately the no-prior baseline. These results motivate distinguishing
elicitation rounds from individual requests.

\paragraph{Comparison at a common requested list length.}
Table~\ref{tab:scale} compares proposers under a $128$-gene request.
Both open-weight priors alone fall below BO, yet improve recall when
incorporated through \haribo{}. Thus, a prior need not be a strong standalone
selection policy to supply useful complementary information. Sonnet~5
provides more enriched nominations in this comparison. 

\begin{table}[!ht]\centering\small
\caption{\textbf{Proposer comparison with a common $128$-gene request}
(six screens, recall@R10, $20$ seeds; pure BO $=0.111$).
Prior-only selection measures nominated genes first and then samples uniformly.
Sonnet~5 uses a shorter list here than in the main comparison.
Qwen2.5-7B returns no in-panel genes on Steinhart, leaving an empty prior
and reducing \haribo{} to the no-prior procedure.}
\label{tab:scale}
\vspace{-2mm}
\begin{tabular}{lccccc}
\toprule
proposer & in-panel names & hit enrichment & pure Prior & \haribo{} & $\Delta$ vs.\ BO \\
\midrule
Qwen2.5-7B      & $98$  & $2.4\times$ & 0.094 & 0.123 & $+0.012$ \\
Qwen2.5-32B     & $119$ & $3.1\times$ & 0.099 & 0.133 & $+0.022$ \\
Claude Sonnet~5 & $121$ & $5.3\times$ & 0.116 & \textbf{0.163} & $\mathbf{+0.052}$ \\
\bottomrule
\end{tabular}
\end{table}

\begin{table}[!ht]\centering\small
\caption{\textbf{Effect of requested list length on unresolved gene symbols.}
Fraction of symbols unresolved by HGNC lookup for Qwen2.5-32B, using one
request and averaging two replicates. Free-length requests return $7$--$15$
symbols; the $128$-gene request returns $94$--$190$.
Scharenberg22 is omitted because its free-length rate varies across replicates.
Figure~\ref{fig:teaser_fig} reports a separate run with different phenotype
wording and a $64$-gene request.}
\label{tab:arch}
\vspace{-3mm}
\resizebox{0.75\textwidth}{!}{
\begin{tabular}{lcc}
\toprule
screen (phenotype) & free-length prompt & \textbf{$128$-gene demand} \\
\midrule
IFNG (IFN-$\gamma$ production, well studied) & $0\%$ & $\mathbf{0\%}$ \\
Steinhart (CRISPRa, GD2 CAR-T)               & $6\%$ & $8\%$ \\
Sanchez21$\downarrow$\ (tau levels in neurons)      & $0\%$ & $56\%$ \\
Sanchez21 (tau levels in neurons)            & $0\%$ & $\mathbf{66\%}$ \\
IL2 (IL-2 production)                        & $0\%$ & $61\%$ \\
Carnevale22 (adenosine suppression)          & $0\%$ & $64\%$ \\
\bottomrule
\end{tabular}}
\end{table}

\paragraph{Requesting a full batch increases fabrication.}
Qwen2.5-32B returns few unresolved symbols when asked only for confident
candidates. Requesting $128$ increases this fraction to $56$--$66\%$ on four
of six screens (Table~\ref{tab:arch}). Some outputs extend familiar
naming patterns, including \texttt{PPP2R5P}, \texttt{PPP2R1C}, and
\texttt{DCTNIP1} on the tau screens. This is consistent with filling the
requested list beyond reliable nominations. IFNG and Steinhart show much
lower rates, indicating that the effect also depends on the target.

\paragraph{Valid symbols do not ensure useful guidance.}
Claude Sonnet~5 produces no fabricated symbols on the evaluated screens
under the same $128$-gene request. Nevertheless, its proposals achieve only
$1.8\times$ hit enrichment on an under-studied phenotype, compared with
approximately $10\times$ on the two best-covered screens. Eliminating
fabricated candidates therefore does not eliminate variation in prior quality.

\paragraph{Alternative elicitation prompts.}
We compare five variants with the original agent prompt on six screens,
using three prompt samples and $20$ paired seeds per sample. The variants
add confidence ordering or \textsc{high}/\textsc{med}/\textsc{low} tiers,
remove the requested list length, or combine the free-length prompt with
either confidence format. On Qwen2.5-32B, the original prompt reaches
$0.131$ recall, compared with $0.109$--$0.123$ for the variants.
Combining all five nomination lists reaches $0.133$, but requires a
five-request ensemble. This sweep uses separate reference runs, accounting
for the difference from $0.133$ in Table~\ref{tab:llm3}.

Removing the target count improves per-gene precision on four of six screens
but reduces list coverage: on Steinhart, it returns $57$ in-panel genes
rather than $126$. Higher nomination precision therefore need not improve
ten-round recall when fewer candidates receive prior guidance. Self-assigned
confidence tiers also fail to order hit precision monotonically, limiting
their use as reliability estimates.

\subsection{Using a GP surrogate}\label{app:gp}

We test whether the prior-as-feature construction extends beyond ridge by
adding $\pi$ as an input dimension of a GP over $u=[\pi;\phi]$, with
posterior mean
\begin{equation}
\widehat y_{\mathrm{GP}}(x)=k\big(u(x),U\big)^\top
\big(K+\sigma_n^2 I\big)^{-1}y.
\label{eq:gp}
\end{equation}
Candidates are selected using GP-UCB
($\widehat y_{\mathrm{GP}}+\beta\sigma_{\mathrm{GP}}$, $\beta=1$)
\citep{srinivas2009gaussian}. The prior dimension's lengthscale $\ell_\pi$
is learned by marginal likelihood and controls sensitivity to that input.
Unlike the ridge coefficient, it does not encode a signed contribution;
the GP can instead represent a decreasing relationship between prior and outcome.

\begin{table}[!ht]\centering\small
\centering\small
\caption{\textbf{Prior integration with ridge and GP surrogates}
(protein, $n=104$, recall@R10). The ridge penalty is selected by
cross-validation and GP hyperparameters by marginal likelihood.
Both surrogates improve on their respective no-prior baselines under
original and inverted ESM2 priors.}
\label{tab:gp}
\resizebox{0.36\textwidth}{!}{
\begin{tabular}{lcc}
\toprule
 & ridge & GP \\
\midrule
pure BO & $0.651$ & $\mathbf{0.678}$ \\
\haribo{} ($+$ESM) & $\mathbf{0.791}$ & $0.768$ \\
\haribo{} ($-$ESM) & $\mathbf{0.769}$ & $0.754$ \\
\bottomrule
\end{tabular}}
\end{table}

GP-UCB achieves higher no-prior recall than ridge ($0.678$ versus $0.651$),
while ridge performs better after adding either prior (Table~\ref{tab:gp}).
With the inverted prior, the GP reaches $0.754$, above its no-prior baseline.
These results show that the empirical benefit of prior integration is not
restricted to ridge, although its signed-coefficient interpretation is.

\subsection{Per-screen learned trust}\label{app:trustcurves}

\begin{figure}[!ht]\centering
\includegraphics[width=\textwidth]{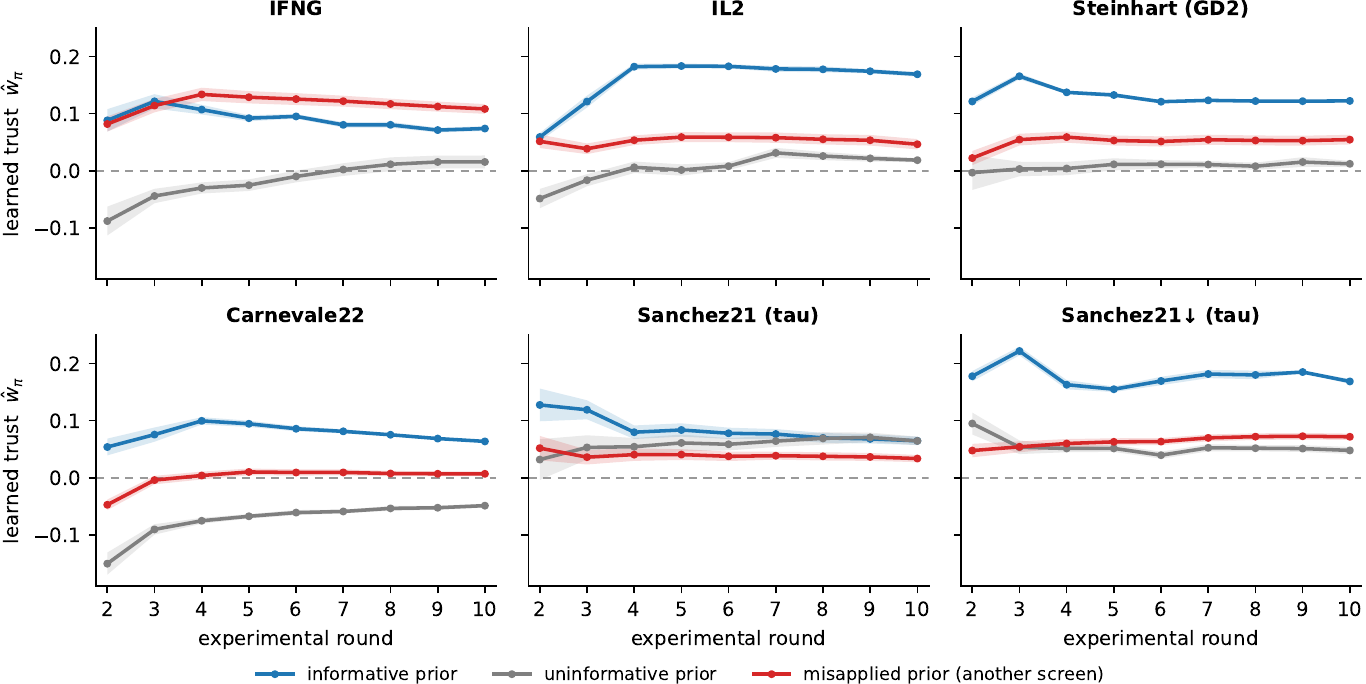}
\vspace{-2mm}
\caption{\textbf{Learned prior coefficients by gene screen.}
Standardized $\hat w_\pi$ for Qwen2.5-32B nominations, shown as means
$\pm1$ standard error over $10$ seeds. The surrogate is not told which
screen generated each list. On IFNG, transferred nominations have higher
hit enrichment ($2.94\times$ versus $1.90\times$) and receive greater
weight. On Sanchez21, the three trajectories converge to similar values.}
\label{fig:trust-screens}
\end{figure}

Figure~\ref{fig:trust-screens} reports learned coefficients across all six
gene screens. On IFNG, transferred nominations have higher hit enrichment
than target-specific nominations and receive a larger coefficient.
Across $12$ screen--model combinations, coefficient ordering agrees with
prior-enrichment ordering in $11$ cases. This correspondence is empirical:
$w_\pi$ measures the contribution conditional on candidate features, whereas
enrichment measures a marginal association with hits.

\subsection{Sensitivity to the fixed blend weight}\label{app:lambda}

Table~\ref{tab:lambda} compares fixed weights across weak, informative,
and inverted priors. The best evaluated $\lambda$ is $0.40$, $0.60$, and
$0.00$, respectively, so no single tested value is optimal in all settings.
At $\lambda=0.5$, the blend exceeds \haribo{} by $0.002$ with the weak
prior, falls below it by $0.015$ with the informative prior, and loses
$0.295$ under inversion, finishing $0.149$ below pure BO.
These results illustrate sensitivity to prior quality. \haribo{} instead
learns its contribution from observations and can assign a negative
coefficient, which the nonnegative sweep does not permit.

\begin{table}[!ht]\centering\small
\caption{\textbf{Fixed-weight sensitivity across prior settings}
(protein, $n=182$ assays, $10$ seeds, recall@R10).
The blend uses $s_\lambda=(1-\lambda)\,\mathrm{z}(\hat\mu)+\lambda\,\mathrm{z}(\pi)$
with fixed $\lambda$, while \haribo{} learns a signed coefficient.
This $10$-seed sweep is separate from the $20$-seed main comparison.}
\label{tab:lambda}
\vspace{-2mm}
\resizebox{0.95\textwidth}{!}{
\begin{tabular}{lcccccc|cc}
\toprule
prior & $\lambda{=}0$ & $0.25$ & $\mathbf{0.4}$ & $\mathbf{0.5}$ & $\mathbf{0.6}$ & $1.0$ & best $\lambda$ & \haribo{} \\
\midrule
agent, weak (corr $+0.08$) & 0.559 & 0.588 & \textbf{0.605} & 0.604 & 0.577 & 0.518 & $0.40$ & 0.602 \\
ESM, good (corr $+0.44$)   & 0.559 & 0.661 & 0.701 & 0.711 & \textbf{0.730} & 0.682 & $0.60$ & 0.726 \\
ESM, adversarial           & \textbf{0.559} & 0.457 & 0.430 & 0.410 & 0.384 & 0.317 & $0.00$ & \textbf{0.705} \\
\bottomrule
\end{tabular}}
\vspace{-2mm}
\end{table}

\subsection{Per-screen results on gene perturbation}\label{app:width}

\begin{figure}[!ht]\centering
\includegraphics[width=\textwidth]{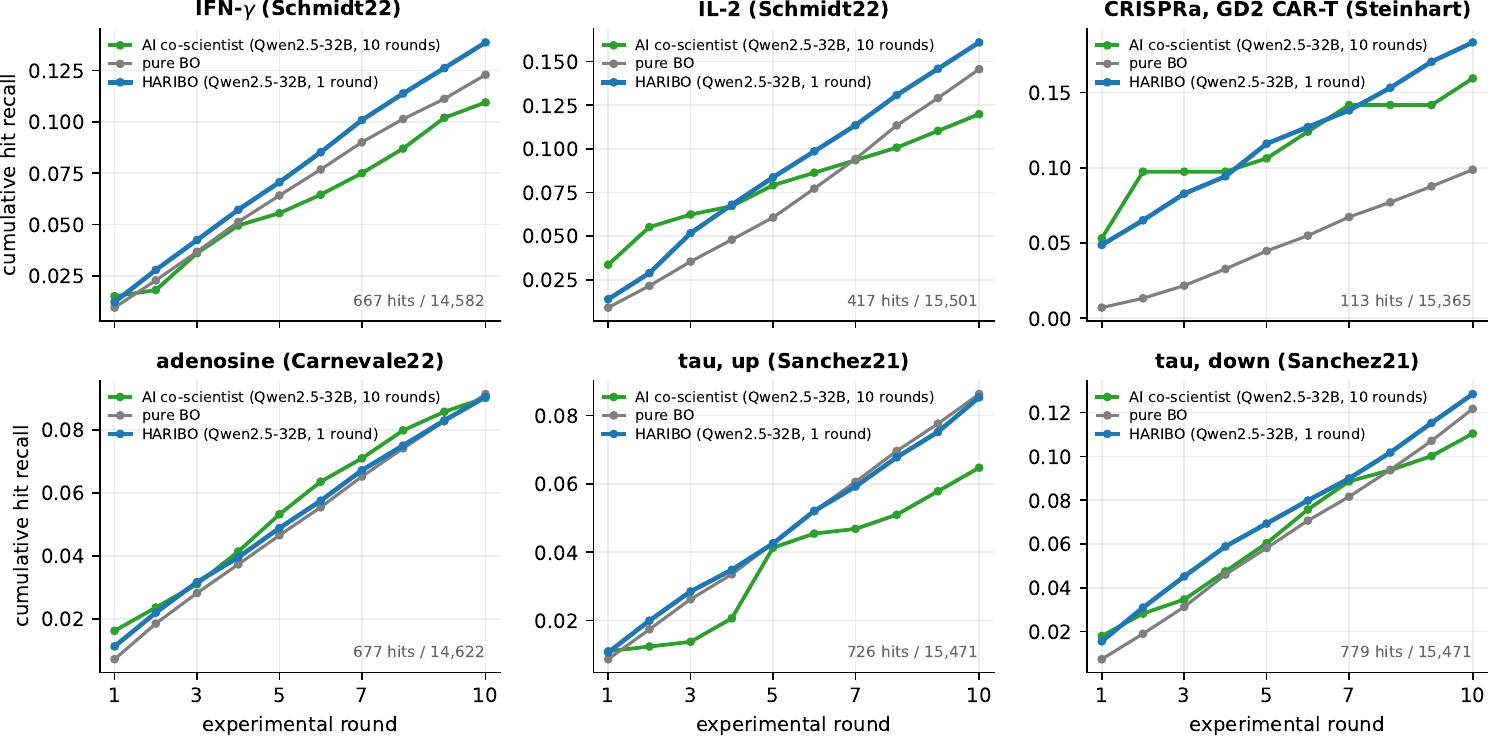}\\[1mm]
\includegraphics[width=\textwidth]{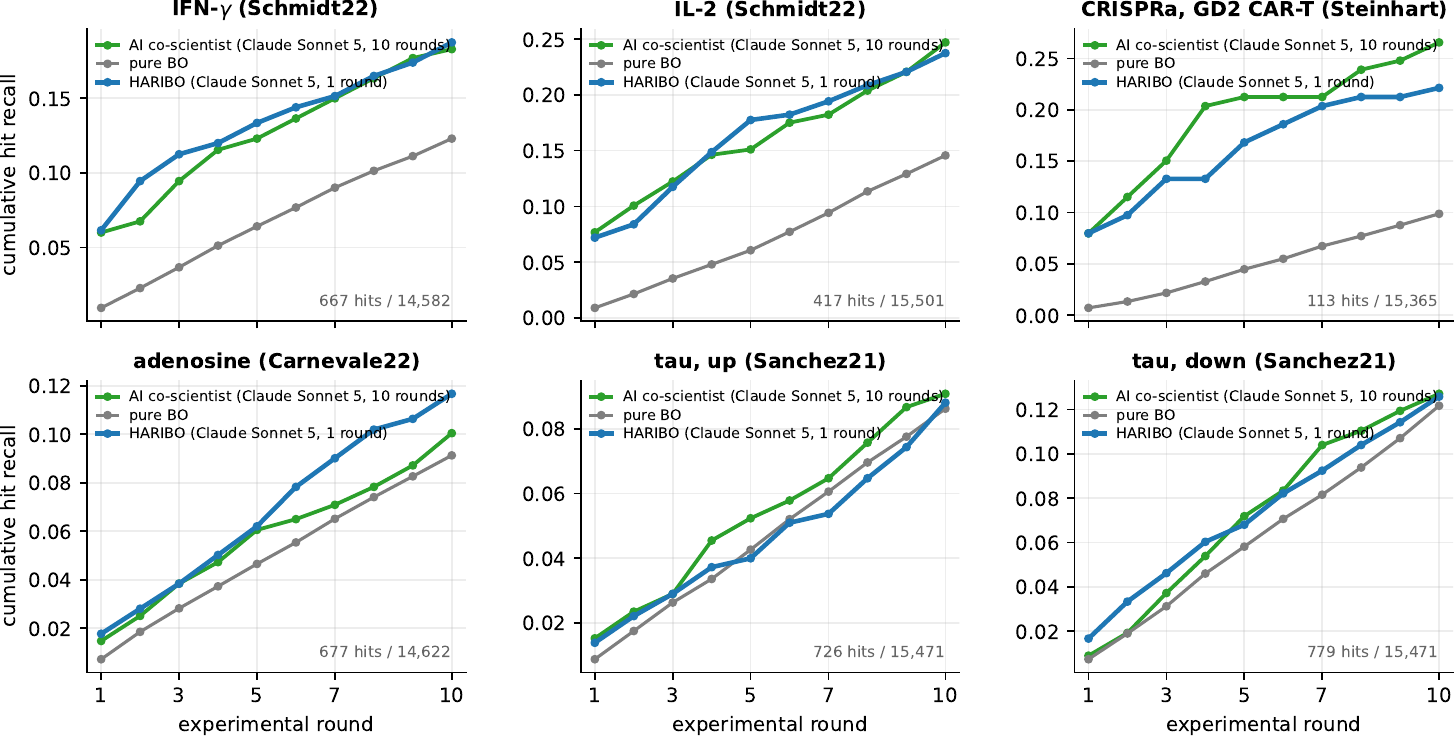}
\vspace{-2mm}
\caption{\textbf{Discovery trajectories across individual gene screens.}
Cumulative hit recall over $10$ experimental rounds with Qwen2.5-32B (top)
and Claude Sonnet~5 (bottom). Each panel compares \haribo{}, pure BO,
and the repeatedly queried agent on one screen. \haribo{} obtains its prior
before experimentation, while the agent receives experimental feedback and
generates new proposals at each round. Candidate-pool sizes and hit counts
are shown within each panel.}
\label{fig:wide-screens}
\end{figure}

Figure~\ref{fig:wide-screens} complements the aggregate results in
Sec.~\ref{sec:trust} with discovery trajectories for each of the six gene
screens. Each panel compares \haribo{}, pure BO, and the repeatedly queried
agent, making variation across biological targets and experimental rounds
visible alongside the overall averages. The candidate-pool sizes and hit
counts provide context for differences in recall across screens. With Claude Sonnet~5, the agent's advantage is most apparent on
Steinhart, whereas \haribo{} achieves higher recall on Carnevale22,
highlighting variation across screens within the same domain.

